\pdfoutput=1
\documentclass{article}

\newcommand{\widetable}[1]{{\expandafter\let\expandafter\table\csname table*\endcsname
  \expandafter\let\expandafter\endtable\csname endtable*\endcsname \input{#1}}}

\usepackage{microtype}
\usepackage{fix-cm}
\usepackage{graphicx}
\usepackage{subcaption}
\usepackage{booktabs}
\usepackage{multirow}
\usepackage{colortbl}
\usepackage{xcolor}
\usepackage{tikz}
\usepackage{pgfplots}
\pgfplotsset{compat=1.18}
\usepackage[hyperfootnotes=false]{hyperref}

\usepackage[preprint]{icml2026}
\hypersetup{pdfsubject={}}

\usepackage{amsmath}
\usepackage{amssymb}
\usepackage[capitalize,noabbrev]{cleveref}

\definecolor{rowhl}{HTML}{F4E3D6}
\definecolor{rowsub}{HTML}{FAF2EB}
\definecolor{gaincolor}{HTML}{A34400}

\usepackage{xspace}
\usepackage{enumitem}
\newcommand{\method}{\textsc{Dr.~Scout}\xspace}

\icmltitlerunning{Dr.~Scout: Teaching Self-Evolving Search Agents Where to Search Next}

\begin{document}

\twocolumn[
  \icmltitle{\texorpdfstring{\method}{Dr. Scout}: Teaching Self-Evolving Search Agents\texorpdfstring{\\}{ }Where to Search Next}

  \icmlsetsymbol{corr}{$\dagger$}

  \begin{icmlauthorlist}
    \icmlauthor{Zhongan Wang}{zju}
    \icmlauthor{Zhenglin Zhou}{zju}
    \icmlauthor{Zhiliang Wu}{ntu}
    \icmlauthor{Kun Li}{uaeu}
    \icmlauthor{Hehe Fan}{zju,corr}
  \end{icmlauthorlist}
  \icmlaffiliation{zju}{Zhejiang University}
  \icmlaffiliation{ntu}{Nanyang Technological University}
  \icmlaffiliation{uaeu}{United Arab Emirates University}
  \icmlcorrespondingauthor{Hehe Fan}{\mbox{hehefan@zju.edu.cn}}

  \icmlkeywords{Self-Evolving Search Agents, Query Reformulation, Active Exploration, Reinforcement Learning, Test-Time Scaling, Multi-Hop Question Answering, Verification}

  \vskip 0.18in
]

\printAffiliationsAndNotice{\textsuperscript{$\dagger$}Corresponding author. First author: Zhongan Wang \textless{}\mbox{zawangcs@gmail.com}\textgreater{}. }

\begin{abstract}
Self-evolving search agents generate their own training questions and often use a solver's failures to decide \emph{what to ask}, but seldom to teach it \emph{where to search next}.
We introduce \method, a self-evolving framework in which one reference answer supervises many follow-up searches.
It constructs questions directly from raw Wikipedia text without a knowledge graph or trained proposer, and trains the solver with reinforcement learning to find its own evidence.
When an attempt fails, the solver uses \emph{scouting}: it returns to its search history, proposes several alternative queries in one pass, and explores each in an isolated branch.
Successful branches yield teacher-free demonstrations whose supervision begins at the revised turn.
Correct and incorrect branches also train a verifier for use at test time.
Across four shared backbones, greedy \method outperforms the recent self-evolving agent Dr.~Free by 2.0 exact-match points on average, with gains concentrated on multi-hop questions.
Learning from corrections can improve accuracy beyond the same amount of reinforcement learning alone, showing that a solver's own failures can teach it where to search.
At test time, the verifier chooses which questions to revisit and which answers to return, adding a further 2.4 points on average across all six backbones.
\end{abstract}

\section{Introduction}
\label{sec:intro}

\begin{figure}[!t]
\centering
\includegraphics[width=0.94\columnwidth]{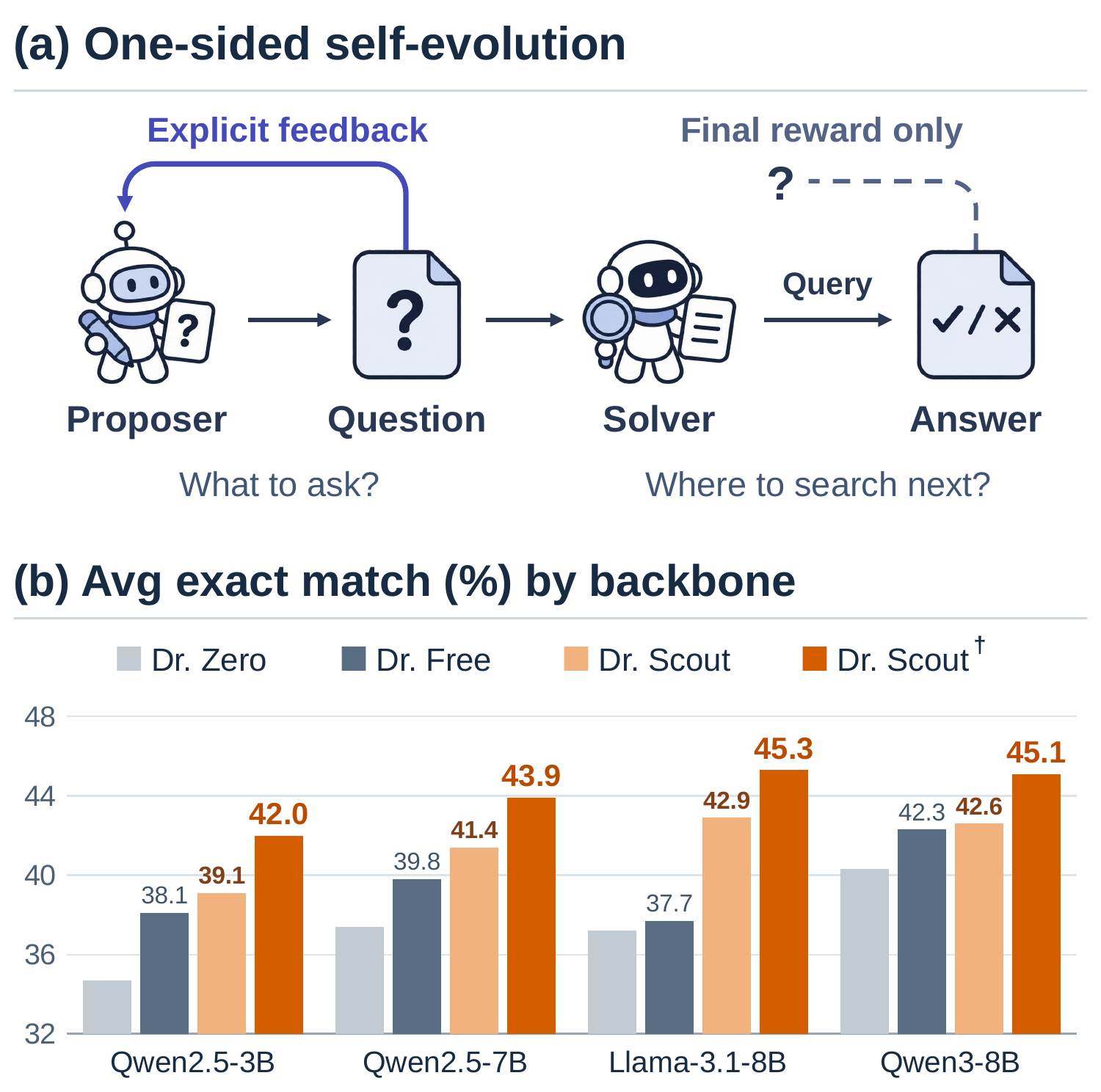}
\vskip -0.08in
\caption{\textbf{Learning where to search next.}
\textbf{(a)}~Prior methods often use failures to choose the next question, but seldom to correct the search.
\textbf{(b)}~Greedy \method leads Dr.~Free on all four shared backbones, and $\dagger$~denotes \method with test-time scouting.}
\label{fig:gap}
\vskip -0.08in
\end{figure}

Self-evolving search agents learn to retrieve and use evidence by training on questions they generate themselves~\citep{lu2026search,yue2026dr,qian2026dr}.
Training typically pairs a \emph{proposer} with a \emph{solver}.
The proposer constructs questions and reference answers from a document collection.
Given only the question, the solver issues queries, reads the retrieved passages, and decides when to answer.
Comparing its answer with the reference provides a reward for reinforcement learning (RL).
The solver's performance then guides the next round of question generation.

Recent work has focused largely on improving the proposer through better question-level feedback.
Difficulty-based methods~\citep{chen2025self,huang2026r,lu2026search,yue2026dr} reward questions that are challenging yet solvable, as judged by the solver's pass rate or answer agreement.
Evidence-based methods tie each question to its sources. They generate questions from documents~\citep{liu2025spice}, reward those that a quoted evidence span measurably helps answer~\citep{arai2026eve}, or build them from knowledge-graph paths whose full evidence chain makes the answer more likely than partial evidence does~\citep{qian2026dr}.
Both directions refine \emph{what to ask}.
The solver's failures can guide that choice, yet the solver itself still learns from the binary outcome of an entire attempt.
We call this imbalance \emph{one-sided self-evolution}, as depicted in \cref{fig:gap}a, because failures help choose the next question but seldom show the solver \emph{where to search next}.
Outcome rewards are coarse for any search agent, but self-evolution compounds the problem.
Many self-evolving methods deliberately target questions the solver often misses, yet lack human demonstrations of how to recover.
Some methods add intermediate supervision from an external knowledge graph~\citep{wu2026knowledge,li2026coevokg} or distill failures into a skill memory~\citep{fu2026self}. We ask whether failures can directly supply corrected searches.

\begin{figure*}[t!]
  \centering
  \includegraphics[width=\textwidth,trim=33bp 28bp 28bp 2.5bp,clip]{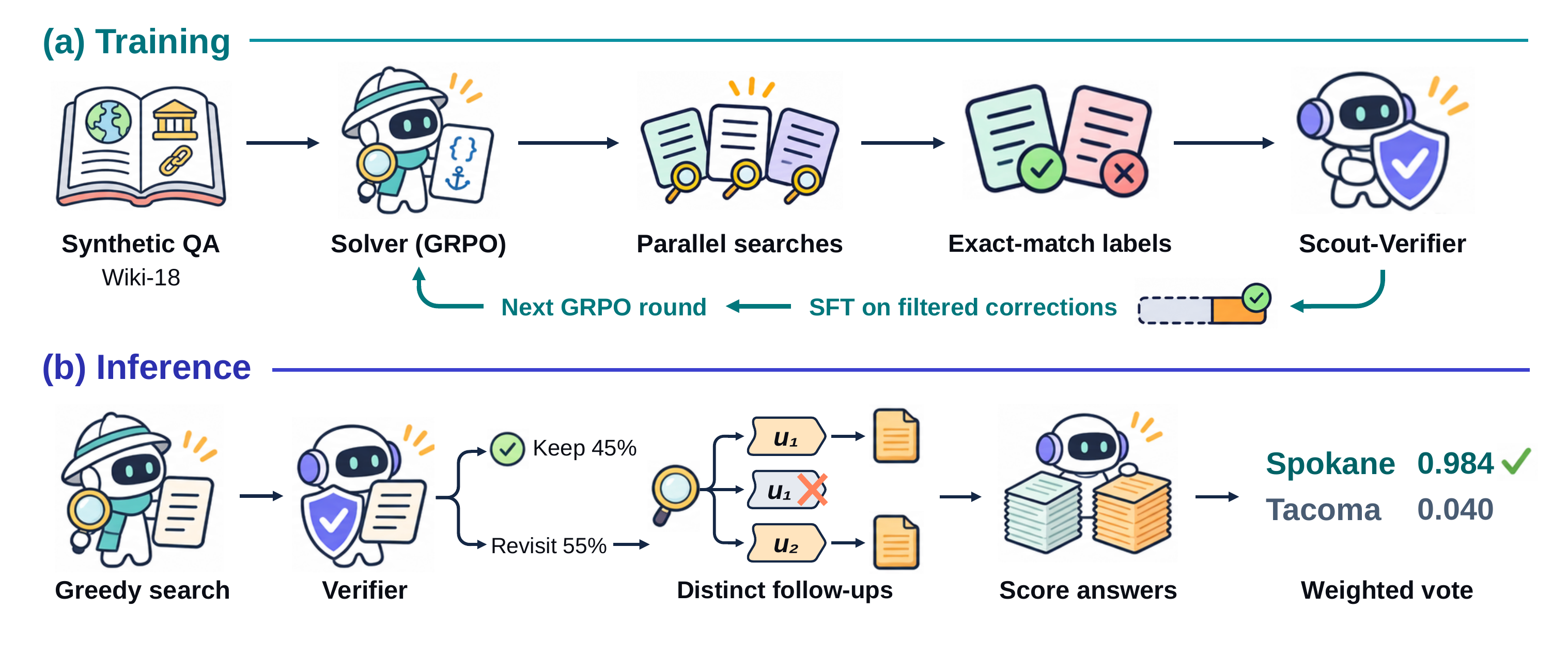}
  \caption{\textbf{Scouting during training and inference.} \textbf{(a)}~Labeled branches train the verifier, and corrective branches supervise the solver starting at the revised turn.
  \textbf{(b)}~\method revisits the 55\% of questions with the lowest verifier scores and takes a verifier-weighted vote. In this example, one vote for Spokane outweighs eight for Tacoma.}
  \label{fig:overview}
\end{figure*}

Every self-generated question comes with a reference answer, and that answer can check further searches as well as the original attempt.
We introduce \method, a self-evolving framework in which \emph{one reference answer supervises many searches}, as illustrated in \cref{fig:overview}.
Question--answer pairs are constructed directly from Wikipedia text without a knowledge graph or a trained proposer.
By withholding the construction evidence, the framework trains the solver to find its own path through RL, and from the second round onward retains questions that the current solver answers inconsistently.
When an attempt fails, \method invokes \emph{scouting}: from its search history, the solver jointly proposes several non-repeating follow-up queries in one pass and executes each in a separate branch.
A single branch that reaches the reference answer is enough to supply a correction.
We keep the earlier history as context, fine-tune the solver from the turn that issues the new query through the correct answer, and resume RL.
Branch outcomes also train a verifier that helps filter corrections and guides selective revisiting and answer selection at test time.

We evaluate \method on single-hop and multi-hop question answering.
With a single greedy trajectory, it outperforms Dr.~Free~\citep{qian2026dr}, the strongest self-evolving baseline in our comparison, by 2.0 exact-match points on average across the four shared backbones in \cref{fig:gap}b.
The gains come from multi-hop questions, where the agent must decide what to search for next.
When more compute is available at test time, scouting from the greedy attempts its verifier scores lowest adds a further 2.4 points on average across all six backbones.
Our contributions are as follows.
\begin{itemize}[leftmargin=1.35em,topsep=2pt,itemsep=2pt,parsep=0pt]
  \item We identify \emph{one-sided self-evolution}, in which failed searches guide question selection but seldom teach recovery, and show through controlled interventions that multi-hop accuracy depends strongly on the follow-up query.
  \item We introduce \method, which mines teacher-free corrections from the solver's follow-up searches, starts supervision at the revised turn, and reuses the labeled branches to train a verifier for test-time revisiting.
  \item We show that \method improves multi-hop search without human demonstrations, and that learning from corrections can add to RL alone, with further gains from test-time scouting.
\end{itemize}

\section{Related Work}
\label{sec:related}

\noindent\textbf{Self-evolving search agents.}
A search agent can improve its training questions by adapting their difficulty to the solver~\citep{lu2026search,yue2026dr}, measuring how much an evidence span helps~\citep{arai2026eve}, or testing whether a question requires the full reasoning path~\citep{qian2026dr}.
Others also supervise the solver with a knowledge graph, rewarding coverage of intermediate entities~\citep{wu2026knowledge} or paths that the graph supports~\citep{li2026coevokg}.
\method requires neither a knowledge graph nor a trained proposer. It hides the construction path and checks follow-up searches against the reference answer alone, so a recovery need not follow the original path.

\noindent\textbf{Learning from search trajectories.}
Search-R1~\citep{jin2025search} trains a model to interleave search and reasoning with an outcome reward.
Agents can also imitate filtered trajectories~\citep{geng2026deepsearch}, though self-distillation from successful rollouts does not reliably bring lasting gains~\citep{yang2026does}.
Recent work studies which actions should receive credit~\citep{huang2026beyond} and rewards searches that raise reference-answer probability~\citep{wang2026information,wang2026evidence}.
These methods learn from searches the agent has already made. \method instead looks for searches it has not tried.

\noindent\textbf{Learning from failed attempts.}
Outside search, Agent-R~\citep{yuan2025agent} splices a correct continuation onto a failed prefix and masks that prefix from the loss.
Among search agents, IGSD~\citep{jiang2026igsd} runs two matched queries from the same failed state and weights self-distillation by their difference in information gain, PivoARL~\citep{guo2026agent} retries from a pivotal turn chosen by self-reflection, CAFE~\citep{liu2026cafe} bootstraps recoveries with a teacher model, and SESA~\citep{fu2026self} distills failures into a skill memory that also shapes later training.
\method differs in where the correction comes from. The solver proposes several distinct queries for the same failure, and the reference answer of its self-generated question identifies which of them to learn from.

\noindent\textbf{Exploration at test time.}
Multiple attempts can also improve answers at inference time.
DivInit~\citep{murali2026beyond} also draws diverse queries in a single call, but only for the first turn of parallel rollouts. We instead propose follow-ups for questions whose first attempt receives a low verifier score, conditioned on the searches already made.
Building on learned verification~\citep{cobbe2021training} and passage-based voting~\citep{kook2026beyond}, we reuse a verifier trained on synthetic branch outcomes to decide which questions to revisit and how much weight to assign each candidate.

\section{\method}
\label{sec:method}

\method uses the solver's failures on both sides of self-evolution: questions the solver answers inconsistently form the next training pool, while its failed attempts supply corrected searches.
As shown in \cref{fig:overview}a, we train the solver on synthetic questions for one or two RL rounds, each with a new question pool.
For policies trained on corrections, we then scout alternative queries for failed attempts, run a single stage of supervised fine-tuning (SFT) on successful recoveries, and finish with a final RL round.
At inference time, the trained solver answers questions on its own through greedy decoding, or optionally invokes test-time scouting as described in \cref{sec:verifier}.

\subsection{Training on Self-Generated Questions}
\label{sec:training}
\label{sec:prelim}

\noindent\textbf{Building questions.}
We construct question--answer pairs $(q,y)$ directly from Wikipedia-2018 (Wiki-18, \citealp{karpukhin2020dense}).
A deterministic program assembles the evidence, and a frozen Qwen2.5-3B-Instruct writer, no larger than any trained solver and never updated, merely verbalizes each hop while all searches and corrections come solely from the solver.
We target a mixture of 75\% bridge questions, built by following title mentions for one to four hops, and 25\% comparison questions, built by retrieving pairs of entities for numeric or balanced yes/no comparisons.

We apply an \emph{information-gain filter} to verify that the full evidence chain makes the reference answer more predictable than shorter contexts.
Following \citet{qian2026dr}, let $\ell(y\mid q,c)$ denote the writer's mean per-token log-likelihood of the answer in context $c$.
We retain a chain when
\[
  \ell(y\mid q,c_{\mathrm{full}}) >
  \max_{c\in\mathcal{B}}\ell(y\mid q,c),
\]
where $\mathcal{B}$ comprises the empty context, a single top-3 retrieval for $q$, and for multi-hop chains the source passage alone and each individual passage.
We remove the construction path before training.
The solver receives $q$ and must choose its own queries.

\noindent\textbf{Adapting to the current solver.}
The solver $\pi_\theta$ alternates between reasoning and searching, retrieving three passages per query.
From the second round onward, it attempts each candidate question four times.
We keep questions with both correct and incorrect attempts, then draw fresh trajectories for training.

\noindent\textbf{Learning from outcomes.}
We use group relative policy optimization (GRPO, \citealp{shao2024deepseekmath}).
Each trajectory $\tau$ with answer $a$ earns
\[
 R(\tau)=\operatorname{EM}(a,y)+0.1\,\operatorname{format}(\tau),
\]
where $\operatorname{EM}(a,y)$ is normalized exact match and $\operatorname{format}(\tau)$ takes values in $\{0,0.5,1\}$ to score how the trajectory ends, with full credit for a well-formed answer and half credit for a complete search call or tool response without an answer.
GRPO samples $G$ trajectories per question and assigns all generated tokens in each trajectory the same group-normalized advantage.
Consequently, an incorrect answer can penalize even a useful early search.

\noindent\textbf{Keeping tool calls valid.}
A negative advantage can also penalize a well-formed call, and in some later rounds the solver stops producing complete answers.
For Qwen models we add a \emph{tool-call anchor} to preserve the syntax of valid calls.
Letting $\mathcal{M}_{\mathrm{syn}}$ denote their wrapper and closing-tag token positions, our objective is
\begin{equation}
 \mathcal{L}_{\mathrm{RL}} =
 \mathcal{L}_{\mathrm{GRPO}} -
 \frac{\lambda}{|\mathcal{M}_{\mathrm{syn}}|}
 \sum_{t\in\mathcal{M}_{\mathrm{syn}}}\log\pi_\theta(z_t\mid z_{<t}),
 \label{eq:scaffold}
\end{equation}
where $z_{<t}$ is the token prefix before $z_t$ and the auxiliary term is omitted when $\mathcal{M}_{\mathrm{syn}}$ is empty.
The anchor excludes the opening tag, query text, and first token after the query.
We set $\lambda=1$ on Qwen models. Llama-3 models use plain-text search tags rather than structured tool-call wrappers, so we set $\lambda=0$ on Llama-3.

\subsection{Scouting from Failed Searches}
\label{sec:scouting}

\noindent\textbf{Returning to a failed search.}
After one or two rounds of RL we run the solver on synthetic questions.
For an incorrect attempt, we retain its search history $h$, consisting of the queries $\mathcal{T}_0$ and retrieved passages $\mathcal{D}_0$ preceding the failed final answer.
This history records both the entities the solver has identified and the searches it has already tried.
The solver sees no reference answer in its search prompt.

\noindent\textbf{Joint proposals, separate executions.}
Given $q$ and $h$, the solver proposes a list of up to $K$ follow-up queries in one decoding pass.
Each proposal can take earlier entries into account.
A tabu list~\citep{glover1989tabu} removes queries that duplicate an earlier entry or a previous search after normalization.
We execute each surviving query $u_k$ for $k\in\{1,\dots,K'\}$ in a separate branch.
The branch receives recent history and its own retrieval results, so one branch cannot copy evidence just discovered by another.
Each yields an answer $a_k$ and new passages $\mathcal{D}^{\mathrm{new}}_k$.

\noindent\textbf{Finding corrections.}
For every branch we compute $e_k=\operatorname{EM}(a_k,y)$.
A branch with $e_k=1$ after a failed attempt supplies a candidate correction.
A single successful branch is enough, because the reference identifies it directly.
No teacher model is involved. The solver writes both the follow-up queries and the answers, and the reference only marks which branches are correct.
We examine how much the newly retrieved passages contribute in \cref{sec:rq1,sec:rq3}.

\begin{algorithm}[t]
\caption{Training with verifier-filtered corrections}
\label{alg:training}
\small
\begin{algorithmic}[1]
  \REQUIRE RL solver $\pi_\theta$, synthetic pairs $\mathcal Q$, branch limit $K$, verifier $\pi_V$ trained on labeled synthetic branches.
  \STATE Initialize empty sets $S$ for successes and $C$ for corrections.
  \FOR{each $(q,y)\in\mathcal Q$}
    \STATE Run $\pi_\theta$ on $q$ to obtain history $h$ and answer $a_0$.
    \IF{$\operatorname{EM}(a_0,y)=1$}
      \STATE Save this trajectory as a candidate for $S$.
    \ELSE
      \STATE Jointly propose up to $K$ new queries from $(q,h)$ and filter duplicate queries with a tabu list.
      \FOR{each surviving query $u_k$}
        \STATE Run a separate branch from $u_k$ to obtain answer $a_k$.
        \STATE Compute $e_k\gets\operatorname{EM}(a_k,y)$ and score $p_k$ via $\pi_V$.
      \ENDFOR
      \STATE Among branches with $e_k=1$ and $p_k\ge 0.45$ that pass the answer-string filter, select the query with the highest $p_k$. Skip if none qualifies.
      \STATE Write a brief transition, replay the query from $h$, and complete the trajectory.
      \STATE If the new answer is correct with at most three searches and no repeated queries, add the trajectory to $C$, masking $h$ and retrieved passages in the loss.
    \ENDIF
  \ENDFOR
  \STATE Fine-tune $\pi_\theta$ on equal numbers of examples from $C$ and $S$ using \cref{eq:sft}.
  \STATE Resume GRPO with the updated solver using \cref{eq:scaffold}.
\end{algorithmic}
\end{algorithm}

\subsection{Learning from Corrections}
\label{sec:correction}

\noindent\textbf{Training the verifier.}
We fine-tune a same-family verifier $\pi_V$ on balanced correct and incorrect branches from an earlier scouting pass and reuse it at test time.
Given the question, a candidate answer $a_k$, and its retrieved passages, $\pi_V$ outputs $p_k=\sigma(s_{\mathrm{yes},k}-s_{\mathrm{no},k})$ from its first-token log-probabilities, where $\sigma$ is the logistic sigmoid. Training labels require only answer correctness, avoiding passage-level annotation.

\noindent\textbf{Selecting demonstrations.}
As outlined in \cref{alg:training}, $\pi_V$ selects among branches that already match the reference answer.
Our verifier-filtered recipe uses a score threshold of 0.45 and applies an \emph{answer-string filter} requiring the reference answer to occur in the retrieved text.
We select at most one query per failure, taking the one with the highest verifier score.

\noindent\textbf{Constructing the revised turn.}
To render a correction in the solver's native style, we give the solver the earlier evidence and the selected query and ask it to write a brief transition.
We attach the search call, retrieve its passages, and let the solver finish. We retain successful continuations with at most three total searches and no repeated queries.

\noindent\textbf{Where supervision starts.}
A correction and the original attempt share earlier actions, some useful and others redundant.
We keep this shared history as input and start the loss at the assistant turn containing the revised query, supervising all subsequent assistant tokens through the answer while skipping retrieved text.
As in Agent-R~\citep{yuan2025agent}, masking the failed prefix prevents reinforcing errors, while \method supplies the recovery through teacher-free joint scouting and verifier filtering on self-generated questions.
We mix corrections in equal proportion with initially successful trajectories, supervising every assistant turn in the latter to retain effective searches and stopping decisions.

Let $\mathcal{M}_{\mathrm{corr}}$ be the resulting set of supervised positions across the mixture.
We fine-tune the solver for one epoch with LoRA~\citep{hu2021lora} using
\begin{equation}
  \mathcal{L}_{\mathrm{SFT}} =
  -\frac{1}{|\mathcal{M}_{\mathrm{corr}}|}
   \sum_{t\in\mathcal{M}_{\mathrm{corr}}}\log\pi_\theta(z_t\mid z_{<t}).
  \label{eq:sft}
\end{equation}
We merge the adapter and run a final GRPO round.
The solver now chooses whether to search and what to ask without access to the mined query.
We compare this sequence with continuing GRPO directly from the same parent in \cref{sec:rq2}.

\noindent\textbf{Training variants.}
By default, we mine verifier-filtered corrections across three synthetic question pools.
Qwen2.5-7B and our ablations use single-round corrections without verifier filtering.
Both start supervision at the revised turn.

\subsection{Scouting at Test Time}
\label{sec:verifier}

The default evaluation uses one greedy trajectory.
Given additional compute, we reuse the verifier as shown in \cref{fig:overview}b to rank greedy answers $a_0$ and revisit the lowest-scoring $b\%$ of questions, empty answers first.
For each selected question we scout from its greedy history and score each branch $k\ge 1$ using both $\mathcal{D}_0$ and $\mathcal{D}_k^{\mathrm{new}}$, while $p_0$ is the verifier score of $a_0$ on $\mathcal{D}_0$.
We include $a_0$ in the vote and sum the scores of candidates with the same normalized answer,
\begin{equation}
 \hat a = \operatorname*{arg\,max}_{a\in\mathcal A}
     \sum_{k=0}^{K'}p_k\,\mathbb I[\operatorname{norm}(a_k)=a],
 \label{eq:vote}
\end{equation}
where $K'$ is the number of surviving proposals and $\mathcal A=\{\operatorname{norm}(a_k) : k\in\{0,\dots,K'\},\, \operatorname{norm}(a_k)\neq\varnothing\}$ is the set of nonempty normalized answers.
We assign zero weight to empty answers and return $a_0$ if $\mathcal A$ is empty.
By default, we use $b=55$ and $K=8$ across backbones.

\begin{table*}[p]
\centering
\newcommand{\tg}[1]{\textcolor{gray}{#1}}
\newcommand{\gain}[1]{\textsubscript{\,\textcolor{gaincolor}{#1}}}
\caption{\textbf{Single-trajectory accuracy on four shared backbones.}
Greedy exact match in \%. Avg macro-averages the six large benchmarks other than Bamboogle. Baselines follow \citet{qian2026dr}. Bold is best per backbone, subscripts are gains over Dr.~Free rounded after subtraction, and $^{*}$ marks RL alone. The 3B and 7B policies include correction training.}
\label{tab:main}
\vskip 0.01in
\renewcommand{\arraystretch}{0.85}
\setlength{\tabcolsep}{7.6pt}
\resizebox{\textwidth}{!}{%
\scriptsize
\begin{tabular}{l ccc cccc l}
\toprule
\multirow{2}{*}{\textbf{Methods}} & \multicolumn{3}{c}{\textbf{Single-hop}} & \multicolumn{4}{c}{\textbf{Multi-hop}} & \multirow{2}{*}{\textbf{Avg}} \\
\cmidrule(lr){2-4}\cmidrule(lr){5-8}
 & NQ & TriviaQA & PopQA & HotpotQA & 2Wiki & MuSiQue & Bamboogle & \\
\midrule
\multicolumn{9}{c}{\textit{Qwen2.5-3B-Instruct}} \\
\cmidrule{1-9}
\multicolumn{9}{@{}l}{\textit{Few-shot / Supervised}} \\
\enspace IRCoT \citep{trivedi2023interleaving} & 11.1 & 31.2 & 20.0 & 16.4 & 17.1 & 6.7 & 24.0 & 17.1 \\
\enspace Search-o1 \citep{li2025search} & 23.8 & 47.2 & 26.2 & 22.1 & 21.8 & 5.4 & 32.0 & 24.4 \\
\enspace SFT & 24.9 & 29.2 & 10.4 & 18.6 & 24.8 & 4.4 & 11.2 & 18.7 \\
\enspace R1-Instruct \citep{guo2025deepseek} & 21.0 & 44.9 & 17.1 & 20.8 & 27.5 & 6.0 & 19.2 & 22.9 \\
\enspace Search-R1-Instruct \citep{jin2025search} & 34.1 & 54.5 & 37.8 & 32.4 & 31.9 & 10.3 & 26.4 & 33.5 \\
\addlinespace[1.5pt]
\multicolumn{9}{@{}l}{\textit{Data-Free}} \\
\enspace \tg{Base model} & \tg{17.8} & \tg{30.4} & \tg{26.5} & \tg{18.1} & \tg{20.7} & \tg{6.7} & \tg{14.4} & \tg{20.0} \\
\enspace SQLM \citep{chen2025self} & 26.4 & 43.2 & 25.8 & 22.6 & 23.8 & 6.0 & 15.8 & 24.6 \\
\enspace R-Zero \citep{huang2026r} & 38.9 & 51.3 & 37.0 & 24.3 & 12.8 & 5.2 & 9.6 & 28.3 \\
\enspace Dr.~Zero \citep{yue2026dr} & \textbf{39.7} & \textbf{57.2} & \textbf{43.1} & 29.8 & 29.1 & 9.1 & 20.0 & 34.7 \\
\enspace Dr.~Free \citep{qian2026dr} & 38.0 & \textbf{57.2} & 41.6 & 35.3 & 39.0 & 17.2 & 34.4 & 38.1 \\
\rowcolor{rowhl}
\enspace \textbf{\method} & 39.6 & 55.8 & 41.3 & \textbf{38.0} & \textbf{42.8} & \textbf{17.3} & \textbf{36.8} & \textbf{39.1}\gain{+1.1} \\
\midrule
\multicolumn{9}{c}{\textit{Qwen2.5-7B-Instruct}} \\
\cmidrule{1-9}
\multicolumn{9}{@{}l}{\textit{Few-shot / Supervised}} \\
\enspace IRCoT \citep{trivedi2023interleaving} & 22.4 & 47.8 & 30.1 & 13.3 & 14.9 & 7.2 & 22.4 & 22.6 \\
\enspace Search-o1 \citep{li2025search} & 15.1 & 44.3 & 13.1 & 18.7 & 17.6 & 5.8 & 29.6 & 19.1 \\
\enspace SFT & 31.8 & 35.4 & 12.1 & 21.7 & 25.9 & 6.6 & 11.2 & 22.3 \\
\enspace R1-Instruct \citep{guo2025deepseek} & 27.0 & 53.7 & 19.9 & 23.7 & 29.2 & 7.2 & 29.3 & 26.8 \\
\enspace Search-R1-Instruct \citep{jin2025search} & 39.3 & 61.0 & 39.7 & 37.0 & 41.4 & 14.6 & 36.8 & 38.8 \\
\addlinespace[1.5pt]
\multicolumn{9}{@{}l}{\textit{Data-Free}} \\
\enspace \tg{Base model} & \tg{30.2} & \tg{53.5} & \tg{32.8} & \tg{31.8} & \tg{34.6} & \tg{12.8} & \tg{32.8} & \tg{32.6} \\
\enspace SSP \citep{lu2026search} & 35.4 & 57.6 & 42.8 & 32.2 & 30.4 & 15.4 & 34.4 & 35.6 \\
\enspace KG Paths \citep{wu2026knowledge} & 35.2 & 56.8 & 40.8 & 33.0 & 32.2 & 12.8 & 40.0 & 35.1 \\
\enspace Dr.~Zero \citep{yue2026dr} & \textbf{40.6} & 60.8 & 41.6 & 36.2 & 34.7 & 10.4 & 36.0 & 37.4 \\
\enspace Dr.~Free \citep{qian2026dr} & 39.7 & 61.0 & \textbf{43.8} & 38.7 & 38.9 & 16.4 & 42.4 & 39.8 \\
\rowcolor{rowhl}
\enspace \textbf{\method} & 39.3 & \textbf{61.1} & 40.9 & \textbf{42.4} & \textbf{45.3} & \textbf{19.3} & \textbf{44.0} & \textbf{41.4}\gain{+1.6} \\
\midrule
\multicolumn{9}{c}{\textit{Llama-3.1-8B-Instruct}} \\
\cmidrule{1-9}
\enspace \tg{Base model} & \tg{28.8} & \tg{53.5} & \tg{33.8} & \tg{26.7} & \tg{18.1} & \tg{10.6} & \tg{32.0} & \tg{28.6} \\
\enspace Dr.~Zero \citep{yue2026dr} & \textbf{42.9} & \textbf{64.3} & 45.2 & 31.7 & 31.4 & 7.5 & 16.8 & 37.2 \\
\enspace Dr.~Free \citep{qian2026dr} & 41.5 & 62.5 & \textbf{46.2} & 32.6 & 31.0 & 12.6 & 35.2 & 37.7 \\
\rowcolor{rowhl}
\enspace \textbf{\method}$^{*}$ & 41.5 & 63.2 & 41.6 & \textbf{43.9} & \textbf{45.7} & \textbf{21.6} & \textbf{51.2} & \textbf{42.9}\gain{+5.2} \\
\midrule
\multicolumn{9}{c}{\textit{Qwen3-8B}} \\
\cmidrule{1-9}
\enspace \tg{Base model} & \tg{16.9} & \tg{38.4} & \tg{14.7} & \tg{24.3} & \tg{23.8} & \tg{7.6} & \tg{25.6} & \tg{21.0} \\
\enspace Dr.~Zero \citep{yue2026dr} & 39.5 & 65.2 & 42.0 & 38.5 & 42.8 & 13.5 & 41.6 & 40.3 \\
\enspace Dr.~Free \citep{qian2026dr} & 39.9 & \textbf{66.7} & \textbf{43.8} & 40.3 & 46.5 & 16.6 & \textbf{45.6} & 42.3 \\
\rowcolor{rowhl}
\enspace \textbf{\method}$^{*}$ & \textbf{40.1} & 63.1 & 43.7 & \textbf{41.5} & \textbf{48.4} & \textbf{18.8} & 44.8 & \textbf{42.6}\gain{+0.3} \\
\bottomrule
\end{tabular}%
}
\vskip -0.04in
\end{table*}

\section{Experiments}
\label{sec:experiments}

\subsection{Experimental Setup}
\label{sec:setup}

\noindent\textbf{Benchmarks and metrics.}
Following \citet{jin2025search}, \citet{yue2026dr}, and \citet{qian2026dr}, we evaluate on 51,713 questions from seven benchmarks.
NQ~\citep{kwiatkowski2019natural}, TriviaQA~\citep{joshi2017triviaqa}, and PopQA~\citep{mallen2023not} primarily require one hop.
The multi-hop benchmarks are HotpotQA~\citep{yang2018hotpotqa}, 2WikiMultiHopQA (2Wiki, \citealp{ho2020constructing}), MuSiQue~\citep{trivedi2022musique}, and Bamboogle~\citep{press2023measuring}.
We report normalized exact match (EM).
Our primary metric, \textbf{Avg}, macro-averages EM over the 51,588 questions from the six large benchmarks other than Bamboogle, giving equal weight to the three single-hop and three multi-hop benchmarks.
We report the 125-question Bamboogle benchmark separately in the per-benchmark tables.

\noindent\textbf{Models and comparisons.}
We train six instruction-tuned solvers from the Qwen2.5~\citep{qwen2025qwen2}, Qwen3~\citep{yang2025qwen3}, and Llama-3~\citep{grattafiori2024llama} families.
\Cref{tab:main} compares four of these models with published results on the same Wiki-18 \texttt{e5-base-v2}~\citep{wang2022text} retrieval suite, using baseline scores reported by \citet{qian2026dr}.
Full results for Qwen3-4B and Llama-3.2-3B appear in \cref{tab:app_additional}.
Our primary evaluation runs each trained solver on a single greedy trajectory, with up to five assistant turns and no verifier at inference.
Beyond \cref{tab:scouting}, the scouting analyses in \cref{sec:analysis} use the RL-only policies for Qwen3-4B and Llama-3.2-3B and the single-round correction policy for Qwen2.5-3B.
For Qwen2.5-7B, the experiments that fix the first search in \cref{sec:rq1} use a separately trained RL-only policy.

\noindent\textbf{Training controls.}
We use VeRL~\citep{sheng2025hybridflow} with 50 steps per round, group size $G=5$, and batch size 256 by default.
For each matched comparison, both arms start from the same parent and take the same number of RL steps.
The correction arm additionally mines demonstrations and runs one epoch of SFT.
Together these steps cost less than 15\% of a standard RL round, excluding verifier training.
We assess statistical significance ($p<0.05$) using paired bootstrap tests over 2,000 within-benchmark question resamples with policies and proposals held fixed. Variation across training runs is reported separately, and all differences are computed before rounding.

\noindent\textbf{Implementation details.}
RL uses no KL penalty by default and a learning rate of $10^{-6}$ in Round~1, reduced in Round~2 to $5\times10^{-7}$ on Qwen3-4B and $3\times10^{-7}$ on the 7B and 8B models.
Corrective SFT trains a LoRA adapter with rank 16 for one epoch, at a default learning rate of $2\times10^{-5}$.
The single-round corrections on Qwen2.5-3B use $5\times10^{-5}$. Llama-3.2-3B uses $8\times10^{-6}$ and a KL coefficient of 0.02 in GRPO, with the same penalty in its matched control.
Each verifier is a LoRA adapter trained on balanced synthetic branches for one or two epochs at a learning rate of $10^{-4}$. On Qwen2.5-3B we train both a solver-initialized and a base-initialized adapter, using the solver-initialized verifier by default and their two-verifier ensemble where noted.
Verifier inputs reserve equal space for initial and new passages, while the restarts in \cref{tab:isotok} and the branch sweep in \cref{fig:gating_scaling}b keep the first 7,500 characters.
All jobs run on a single 8-GPU node.

\begin{table}[p]
\centering
\newcommand{\tg}[1]{\textcolor{gray}{#1}}
\caption{\textbf{Accuracy on two additional backbones.} Dr.~Zero and Dr.~Free scores are from \citet{qian2026dr}, who do not specify the Qwen3-4B variant; we use Instruct-2507. Both \method policies include correction training, and $^{\dagger}$ marks optional test-time scouting. Underlining marks the best single trajectory and bold the best score overall.}
\label{tab:app_additional}
\vskip 0.02in
\renewcommand{\arraystretch}{0.96}
\setlength{\tabcolsep}{7.6pt}
\resizebox{\textwidth}{!}{%
\scriptsize
\begin{tabular}{l ccc cccc c}
\toprule
\multirow{2}{*}{\textbf{Methods}} & \multicolumn{3}{c}{\textbf{Single-hop}} & \multicolumn{4}{c}{\textbf{Multi-hop}} & \multirow{2}{*}{\textbf{Avg}} \\
\cmidrule(lr){2-4}\cmidrule(lr){5-8}
 & NQ & TriviaQA & PopQA & HotpotQA & 2Wiki & MuSiQue & Bamboogle & \\
\midrule
\multicolumn{9}{c}{\textit{Qwen3-4B}} \\
\cmidrule{1-9}
\enspace \tg{Base model} & \tg{17.8} & \tg{46.6} & \tg{28.1} & \tg{25.0} & \tg{24.1} & \tg{7.4} & \tg{30.4} & \tg{24.8} \\
\enspace Dr.~Zero \citep{yue2026dr} & 38.7 & 61.6 & 40.3 & 36.2 & 38.8 & 14.0 & 40.8 & 38.3 \\
\enspace Dr.~Free \citep{qian2026dr} & \underline{42.0} & \underline{64.5} & \underline{\textbf{44.9}} & 38.4 & 41.1 & 15.5 & 41.6 & 41.1 \\
\rowcolor{rowhl}
\enspace \textbf{\method} & 41.6 & 63.4 & 42.6 & \underline{43.9} & \underline{48.5} & \underline{22.0} & \underline{\textbf{47.2}} & \underline{43.7} \\
\rowcolor{rowsub}
\enspace \textbf{\method}\smash{$^{\dagger}$} & \textbf{43.7} & \textbf{64.7} & 44.5 & \textbf{45.4} & \textbf{50.3} & \textbf{23.1} & \textbf{47.2} & \textbf{45.3} \\
\midrule
\multicolumn{9}{c}{\textit{Llama-3.2-3B-Instruct}} \\
\cmidrule{1-9}
\enspace \tg{Base model} & \tg{21.4} & \tg{40.8} & \tg{21.1} & \tg{13.3} & \tg{6.2} & \tg{3.6} & \tg{20.8} & \tg{17.7} \\
\rowcolor{rowhl}
\enspace \textbf{\method} & \underline{36.6} & \underline{58.5} & \underline{38.6} & \underline{37.2} & \underline{\textbf{37.5}} & \underline{15.2} & \underline{40.0} & \underline{37.3} \\
\rowcolor{rowsub}
\enspace \textbf{\method}\smash{$^{\dagger}$} & \textbf{40.7} & \textbf{61.1} & \textbf{40.9} & \textbf{40.5} & 37.1 & \textbf{17.3} & \textbf{45.6} & \textbf{39.6} \\
\bottomrule
\end{tabular}%
}
\end{table}

\noindent\textbf{Train--test overlap.}
None of the 34,204 synthetic training questions matches a normalized test question, and all train--test pairs have token-set Jaccard similarity below 0.80.

\subsection{Single-Trajectory Results}
\label{sec:results}

\noindent\textbf{The gains concentrate on multi-hop questions.}
Greedy \method outperforms Dr.~Free on all four shared backbones in \cref{tab:main}, by 2.0 Avg points on average.
The gain comes from multi-hop questions, where \method leads by 5.0 points on average.
We test how much follow-up searches contribute in \cref{sec:rq1}.

\noindent\textbf{Performance across model sizes.}
The two 8B models surpass Dr.~Free with RL alone, with Llama-3.1-8B gaining 5.2 points.
The Qwen2.5-3B and Qwen2.5-7B policies also include correction training, as do Qwen3-4B and Llama-3.2-3B in \cref{tab:app_additional}.
Qwen3-4B reaches 43.7 Avg greedy, outperforming Dr.~Free by 2.6 points on a single trajectory, and 45.3 with test-time scouting.
We compare correction training with matched controls in \cref{tab:internalize} and evaluate test-time scouting separately in \cref{sec:rq3}.

\noindent\textbf{Question diversity and training stability.}
Comparison questions add variety to the training pool, and removing them lowers Round~1 Avg by 0.6 points in the single-run ablation of \cref{tab:ablation_core}.
We use the information-gain filter to screen out questions that do not need their full evidence, and an answer-only reward to leave the solver free to find its own path.
In the lower block, correction training and test-time scouting each help on their own, and their gains add up when combined.
The tool-call anchor matters in later rounds.
In a Qwen2.5-3B run, continuing from Round~2 without it left 8.7\% of Round~3 trajectories ending on an unfinished tool call, against 0.5\% with it.
The matched comparisons in \cref{sec:rq2} all keep the anchor on Qwen models.

\begin{table}[t]
\centering
\caption{\textbf{Training and inference ablations on Qwen2.5-3B.} Round~1 uses a single run. The bottom block combines single-round correction training with four scouting branches at $b=55$ and a two-verifier ensemble. Rows without correction training also omit the tool-call anchor. Bold is best in each block.}
\label{tab:ablation_core}
\vskip 0.03in
\renewcommand{\arraystretch}{1.04}
\setlength{\tabcolsep}{4.2pt}
\footnotesize
\begin{tabular}{l rrr}
\toprule
\textbf{Methods} & \textbf{Single} & \textbf{Multi} & \textbf{Avg} \\
\midrule
\multicolumn{4}{l}{\textbf{Question synthesis, Round~1}} \\
\cmidrule{1-4}
\rowcolor{rowhl}
\textbf{\method} (Round~1) & 42.64 & 28.99 & 35.81 \\
w/o info-gain filter & \textbf{42.65} & \textbf{30.38} & \textbf{36.52} \\
w/o comparison questions & 42.35 & 28.05 & 35.20 \\
w/ gold-evidence reward & \textbf{42.65} & 30.21 & 36.43 \\
\midrule
\multicolumn{4}{l}{\textbf{Training and inference}} \\
\cmidrule{1-4}
\rowcolor{rowhl}
\textbf{\method} (full) & \textbf{48.91} & \textbf{34.73} & \textbf{41.82} \\
w/o correction training & 47.77 & 33.82 & 40.80 \\
w/o test-time scouting & 45.23 & 32.66 & 38.94 \\
w/o both & 44.12 & 31.76 & 37.94 \\
\bottomrule
\end{tabular}
\vskip -0.06in
\end{table}

\section{Learning from Follow-up Searches}
\label{sec:analysis}

We ask whether the next search matters, whether failures can be turned into a training signal for the solver, and whether the same scouting helps at test time.

\subsection{RQ1. Does the next search matter?}
\label{sec:rq1}
\label{sec:matrices}

\begin{figure}[t]
\centering
\input{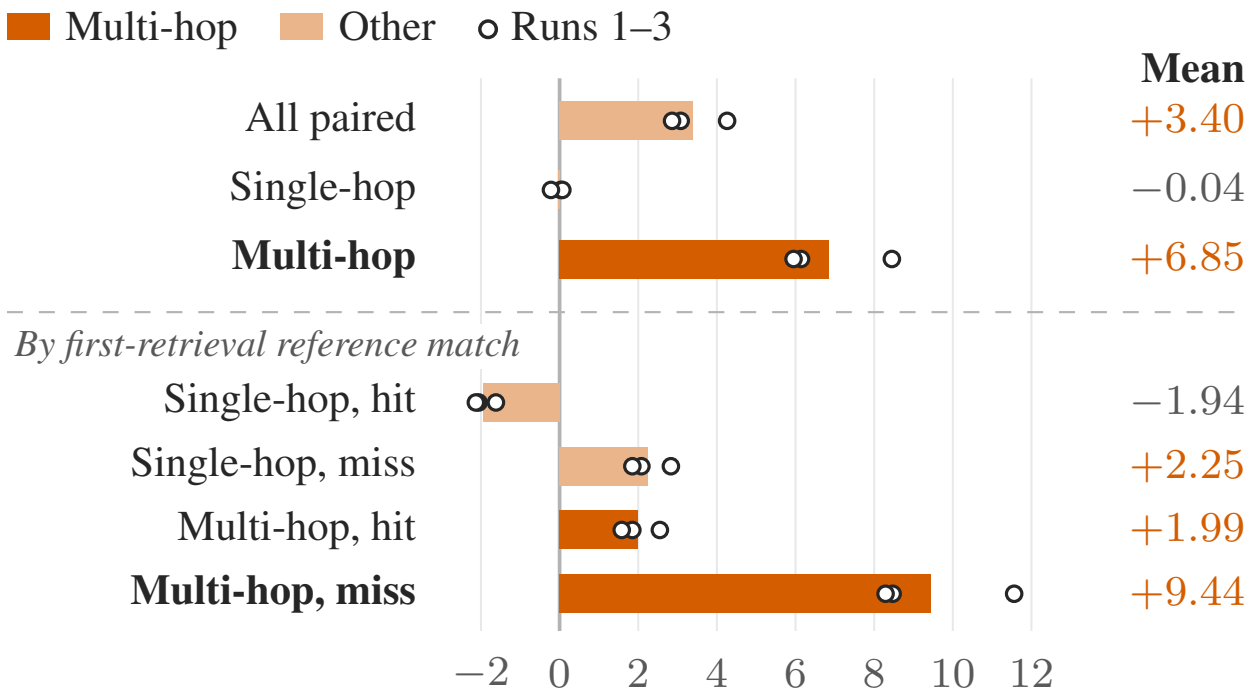}
\begin{tikzpicture}[x=1pt,y=1pt,
    lab/.style={sc text,anchor=east},
    val/.style={sc text,anchor=east,font=\scPlotFont},
    gridline/.style={draw=scGrid,line width=.38pt}]
\path[use as bounding box] (0,0) rectangle (234,132);

\node[sc text,anchor=west] at (0,126) {%
  \scBarKey{scTabu}{Multi-hop}\quad
  \scBarKey{scGreedy}{Other}\quad
  \tikz[baseline=-2.1pt]{\draw[scInk,fill=white,line width=.65pt] (0,0) circle (1.55pt);}\kern2.5pt Runs 1--3};

\foreach \n in {-2,0,2,4,6,8,10,12}{
  \draw[gridline] ({104+7.4*\n},13) -- ({104+7.4*\n},117);
  \node[sc text,text=scTick] at ({104+7.4*\n},5) {$\n$};
}
\draw[scAxis,line width=.7pt] (104,13) -- (104,117);
\node[sc text,anchor=east,font=\scPlotFont\bfseries] at (233,119) {Mean};

\foreach \y/\name/\mean/\rA/\rB/\rC/\barcol/\valcol/\isbold in {
  109/All paired/3.40/3.08/4.26/2.86/scGreedy/scTabu/0,
  96/Single-hop/-0.04/0.03/0.07/-0.22/scGreedy/scTick/0,
  83/Multi-hop/6.85/6.14/8.45/5.95/scTabu/scTabu/1}{
  \ifnum\isbold=1
    \node[lab,font=\scPlotFont\bfseries] at (77,\y) {\name};
    \node[val,text=\valcol,font=\scPlotFont\bfseries] at (233,\y) {$+\mean$};
  \else
    \node[lab] at (77,\y) {\name};
    \pgfmathparse{\mean>=0 ? 1 : 0}
    \ifnum\pgfmathresult=1
      \node[val,text=\valcol] at (233,\y) {$+\mean$};
    \else
      \node[val,text=\valcol] at (233,\y) {$\mean$};
    \fi
  \fi
  \fill[\barcol] (104,{\y-3.6}) rectangle ({104+7.4*\mean},{\y+3.6});
  \foreach \r in {\rA,\rB,\rC}{
    \draw[scInk,fill=white,line width=.6pt] ({104+7.4*\r},\y) circle (1.45pt);
  }
}

\draw[scAxis,line width=.4pt,dashed] (0,73) -- (233,73);
\node[sc text,anchor=west,font=\fontsize{7.2}{8}\selectfont\itshape,text=scTick,fill=white,inner xsep=1.5pt,inner ysep=1pt] at (0,66.5) {By first-retrieval reference match};

\foreach \y/\name/\mean/\rA/\rB/\rC/\barcol/\valcol/\isbold in {
  56/{Single-hop, hit}/-1.94/-1.62/-2.06/-2.13/scGreedy/scTick/0,
  44/{Single-hop, miss}/2.25/2.08/2.83/1.85/scGreedy/scTabu/0,
  32/{Multi-hop, hit}/1.99/1.85/2.55/1.58/scTabu/scTabu/0,
  20/{Multi-hop, miss}/9.44/8.47/11.56/8.29/scTabu/scTabu/1}{
  \ifnum\isbold=1
    \node[lab,font=\scPlotFont\bfseries] at (77,\y) {\name};
    \node[val,text=\valcol,font=\scPlotFont\bfseries] at (233,\y) {$+\mean$};
  \else
    \node[lab] at (77,\y) {\name};
    \pgfmathparse{\mean>=0 ? 1 : 0}
    \ifnum\pgfmathresult=1
      \node[val,text=\valcol] at (233,\y) {$+\mean$};
    \else
      \node[val,text=\valcol] at (233,\y) {$\mean$};
    \fi
  \fi
  \fill[\barcol] (104,{\y-3.6}) rectangle ({104+7.4*\mean},{\y+3.6});
  \foreach \r in {\rA,\rB,\rC}{
    \draw[scInk,fill=white,line width=.6pt] ({104+7.4*\r},\y) circle (1.45pt);
  }
}
\end{tikzpicture}
\vskip -0.04in
\caption{\textbf{Swapping in the next search call helps on multi-hop questions.} EM change on Qwen2.5-3B when the control uses our next call. \emph{Hit} indicates that the first-retrieval passages contain the reference answer.}
\label{fig:rq1}
\vskip -0.10in
\end{figure}

\noindent\textbf{The advantage of our questions emerges after the first search.}
We train three pairs of Qwen2.5-3B policies with RL alone, separate from those in \cref{tab:main}.
In each pair, one policy learns from our questions, and the control learns from questions generated by our re-run of the Dr.~Zero proposer~\citep{yue2026dr}.
Under the standard search budget, our policy wins in every pair, by 3.8 Avg points on average.
When both must answer after a single search, it loses in every pair, by 3.2 points.
Its advantage therefore depends on the searches that follow.

To test whether the query itself matters, we take questions where the control stopped after one search but our policy continued.
We return to the control's first search and prompt it to continue with either a follow-up query of its own or ours, then finish freely.
In \cref{fig:rq1}, our query raises multi-hop EM by 6.9 points on average and leaves single-hop EM almost unchanged.
Splitting by whether the first retrieval already contains the reference answer sharpens the picture: multi-hop misses gain 9.4 points, whereas single-hop hits drop 1.9 points when forced to search again.
Our policy wrote that query after its own first search, which may have found better passages.
Yet on questions where both policies first retrieved the same passages, the overall gain rises from 3.4 to 6.0 points.

\begin{figure}[t]
\centering
\input{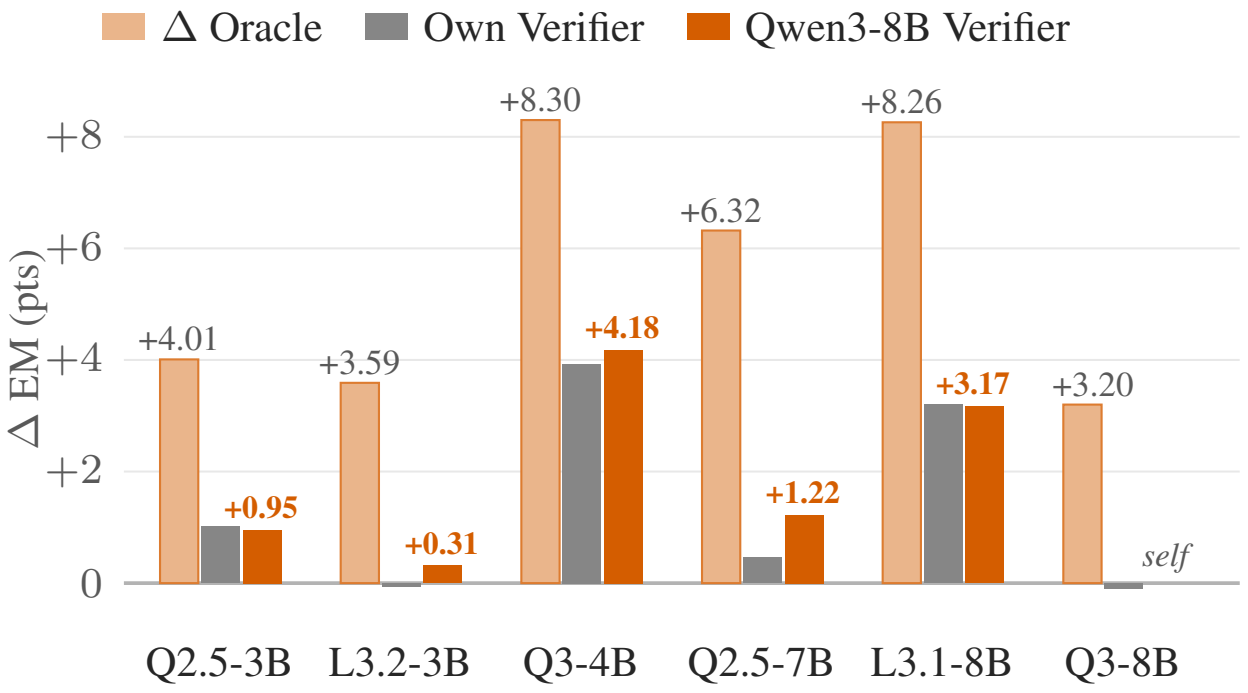}
\begin{tikzpicture}[x=1pt,y=1pt,
    gridline/.style={draw=scGrid,line width=.38pt},
    vlab/.style={font=\fontsize{6.6}{7.5}\selectfont,inner sep=0pt,outer sep=0pt}]
\path[use as bounding box] (0,0) rectangle (234,136);

\node[sc text,anchor=west] at (18,130) {%
  \scBarKey{scGreedy}{$\Delta$ Oracle}\quad
  \scBarKey{scRestart!75}{Own Verifier}\quad
  \scBarKey{scTabu}{Qwen3-8B Verifier}};

\foreach \v in {2,4,6,8}{
  \draw[gridline] (22,{26+10.5*\v}) -- (232,{26+10.5*\v});
  \node[sc text,text=scTick,anchor=east] at (18,{26+10.5*\v}) {$+\v$};
}
\draw[scAxis,line width=.7pt] (22,26) -- (232,26);
\node[sc text,text=scTick,anchor=east] at (18,26) {$0$};
\node[sc text,text=scTick,rotate=90] at (4,70) {$\Delta$ EM (pts)};

\foreach \cx/\short/\oracle/\ownv/\bigv/\hasbig/\olbl/\blbl/\ox/\bx in {
  40/Q2.5-3B/4.01/1.02/0.95/1/+4.01/+0.95/0/0,
  74/L3.2-3B/3.59/-0.06/0.31/1/+3.59/+0.31/0/0,
  108/Q3-4B/8.30/3.93/4.18/1/+8.30/+4.18/0/0,
  142/Q2.5-7B/6.32/0.46/1.22/1/+6.32/+1.22/0/0,
  176/L3.1-8B/8.26/3.20/3.17/1/+8.26/+3.17/0/-2.0,
  210/Q3-8B/3.20/-0.10/0.00/0/+3.20/self/2.0/0}{
  \fill[scGreedy,draw=scGreedyEdge,line width=.4pt] ({\cx-11.2},26) rectangle ({\cx-4.0},{26+10.5*\oracle});
  \node[vlab,text=scTick,anchor=south] at ({\cx-7.6+\ox},{27.6+10.5*\oracle}) {\olbl};
  \fill[scRestart!75] ({\cx-3.4},26) rectangle ({\cx+3.8},{26+10.5*\ownv});
  \ifnum\hasbig=1
    \fill[scTabu] ({\cx+4.4},26) rectangle ({\cx+11.6},{26+10.5*\bigv});
    \node[vlab,text=scTabu,font=\fontsize{6.0}{7.0}\selectfont\bfseries,anchor=south] at ({\cx+7.8+\bx},{28.2+10.5*\bigv}) {\blbl};
  \else
    \node[vlab,text=scTick,font=\fontsize{6.3}{7}\selectfont\itshape,anchor=south] at ({\cx+8.0},28) {self};
  \fi
  \node[sc text,anchor=north] at (\cx,14) {\short};
}
\end{tikzpicture}
\vskip -0.04in
\caption{\textbf{Joint proposals raise oracle EM on all six backbones.} Gain of joint over independent proposals in oracle EM and verifier-selected final EM, averaged over three seeds, with seed~1 used for the Qwen3-8B verifier transfer.}
\label{fig:selection}
\vskip -0.10in
\end{figure}

\noindent\textbf{Joint proposals cover more correct answers.}
Since the next query matters, scouting should try several different ones.
We fix each solver's first search and compare two ways to propose up to eight follow-ups, writing them as one list or keeping the distinct queries among 16 independent samples.
We measure \emph{oracle EM}, the fraction of questions with at least one correct candidate.
The list wins on all six backbones and every proposal seed, by 5.6 points on average in \cref{fig:selection}.
It uses fewer proposal tokens and still contains nearly eight different queries, while the independent samples yield about four.
Most of its lead comes from this variety. Even with equal numbers of distinct queries, the list still leads by 1.4 points on average.
When the stronger Qwen3-8B verifier picks the final answer, the list also wins in final EM on all five other backbones, by 2.0 points on average.

\noindent\textbf{The gain comes from new passages.}
We keep the proposed queries fixed and change only the passages each branch reads, on questions with at least two follow-ups.
Giving every branch the first search's passages lowers oracle EM by 9.6 points on average.
Exchanging the new passages among a question's branches lowers it by only 0.6 points.
What helps is retrieving the missing evidence at all, and it matters little which branch receives it.

\subsection{RQ2. Can agents learn from failed searches?}
\label{sec:rq2}
\label{sec:ablations}

On synthetic questions, the reference answer identifies a successful correction even when most branches fail.
We now test whether learning from these corrections improves greedy accuracy, with no scouting at test time.
Each comparison starts from the same parent policy and takes the same number of GRPO steps, with or without corrective SFT beforehand.

\begin{table}[t]
\centering
\caption{\textbf{What should the solver imitate?} Single-run greedy EM on Qwen2.5-3B after 50 anchored GRPO steps. Both correction rows use single-round corrections and differ only in where supervision begins.}
\label{tab:training_core}
\smallskip
\renewcommand{\arraystretch}{1.07}
\setlength{\tabcolsep}{3.8pt}
\footnotesize
\begin{tabular}{lrrr}
\toprule
\textbf{Supervision before GRPO} & \textbf{Single} & \textbf{Multi} & \textbf{Avg} \\
\midrule
None (direct GRPO) & 43.96 & 31.73 & 37.85 \\
Initially correct only & 43.83 & 32.09 & 37.96 \\
\midrule
Corrections, full trajectory & 44.45 & 32.46 & 38.46 \\
\rowcolor{rowhl}
Corrections, from revision & \textbf{45.23} & \textbf{32.66} & \textbf{38.94} \\
\bottomrule
\end{tabular}
\vskip -0.08in
\end{table}

\noindent\textbf{Corrections teach more than extra practice.}
Any additional fine-tuning might help, so we first control for it on Qwen2.5-3B in \cref{tab:training_core}.
Fine-tuning on questions the solver already answers raises Avg by only 0.1 points, with the same number of examples and updates.
Training on corrections adds 0.6 points when the whole trajectory is supervised and 1.1 when supervision starts at the revised query.
The solver benefits more when it does not also imitate the searches that led to the failure.
With verifier filtering, correction training improves both of our runs, so we use filtered corrections below.

\noindent\textbf{One round of correction is enough.}
On Qwen2.5-3B, applying corrective SFT once before the final RL round ends 1.3 points above applying it in every round.

\begin{table}[t]
\centering
\newcommand{\pos}[1]{\textcolor{gaincolor}{#1}}
\caption{\textbf{Greedy Avg after correction training.} $\Delta_1$ and $\Delta_2$ report two runs of corrective SFT plus GRPO minus matched direct GRPO, whose two-run mean is Direct. Bold indicates $p<0.05$.}
\label{tab:internalize}
\vskip 0.02in
\renewcommand{\arraystretch}{1.04}
\setlength{\tabcolsep}{7pt}
\footnotesize
\begin{tabular}{l r r r r}
\toprule
\textbf{Backbone} & \textbf{Direct} & \textbf{$\Delta_1$} & \textbf{$\Delta_2$} & \textbf{Mean $\Delta$} \\
\midrule
\rowcolor{rowhl}
Qwen2.5-3B & 37.99 & $\mathbf{\pos{+1.30}}$ & $\mathbf{\pos{+0.79}}$ & $\pos{+1.04}$ \\
Llama-3.2-3B & 37.05 & $+0.32$ & $-0.14$ & $+0.09$ \\
\rowcolor{rowhl}
Qwen3-4B & 42.29 & $\mathbf{\pos{+1.54}}$ & $\mathbf{\pos{+0.74}}$ & $\pos{+1.14}$ \\
\bottomrule
\end{tabular}
\end{table}

\noindent\textbf{The gains hold across runs.}
On Qwen2.5-3B and Qwen3-4B, correction training beats direct GRPO in both runs of each model, by 1.0 and 1.1 Avg points on average in \cref{tab:internalize}.
Single-hop and multi-hop accuracy both rise.
It also saves RL steps. On Qwen2.5-3B, 50 steps after corrective SFT match 100 steps of RL alone.

\noindent\textbf{Scouting adds gains beyond greedy training.}
While correction training lifts greedy accuracy on Qwen2.5-3B and Qwen3-4B, test-time scouting adds 2.3 points on Llama-3.2-3B and 2.4 to 2.5 points on both RL-only 8B models in \cref{tab:scouting}.

\subsection{RQ3. Does scouting also help at test time?}
\label{sec:rq3}
\label{sec:selection}

Revisiting the 55\% of questions with the lowest verifier scores raises greedy Avg by 2.4 points on average across all six backbones in \cref{tab:scouting}.
On Qwen2.5-3B, this takes about five times the greedy runtime.
In \cref{fig:gating_scaling}a, score-based revisiting leads random selection by 1.5 points at 30\%, and revisiting 55\% already captures 97\% of the full gain with four branches.
Scaling branch count in \cref{fig:gating_scaling}b brings the largest jump on the first branch, lifting Qwen2.5-3B to 40.7 Avg, above 7B Dr.~Free, and reaching 42.0 at eight branches.

\begin{table}[t]
\centering
\newcommand{\pos}[1]{\textcolor{gaincolor}{#1}}
\caption{\textbf{Optional test-time scouting.} Avg EM for the policies in \cref{tab:main,tab:app_additional}, using $b=55$ and $K=8$. Gains are rounded after subtraction.}
\label{tab:scouting}
\vskip 0.02in
\renewcommand{\arraystretch}{1.04}
\setlength{\tabcolsep}{7pt}
\footnotesize
\begin{tabular}{l r r r}
\toprule
\textbf{Backbone} & \textbf{Greedy} & \textbf{Scouting} & \textbf{Gain} \\
\midrule
Qwen2.5-3B & 39.14 & 42.01 & $\pos{+2.9}$ \\
Llama-3.2-3B & 37.25 & 39.59 & $\pos{+2.3}$ \\
Qwen3-4B & 43.66 & 45.28 & $\pos{+1.6}$ \\
Qwen2.5-7B & 41.37 & 43.92 & $\pos{+2.6}$ \\
Llama-3.1-8B & 42.89 & 45.29 & $\pos{+2.4}$ \\
Qwen3-8B & 42.60 & 45.10 & $\pos{+2.5}$ \\
\midrule
\rowcolor{rowhl}
\textbf{Mean} & 41.15 & 43.53 & $\pos{+2.4}$ \\
\bottomrule
\end{tabular}
\vskip -0.06in
\end{table}

\begin{figure}[t]
\centering
\input{figures/plot_styles}
\begin{subfigure}[t]{0.495\columnwidth}
\centering
\begin{tikzpicture}
\path[use as bounding box] (0,0) rectangle (115pt,84pt);
\begin{axis}[
    sc axis,at={(25pt,18pt)},width=86pt,height=62pt,
    xmin=0,xmax=100,ymin=38.6,ymax=42.45,
    xtick={0,30,55,100},ytick={39,40,41,42},
]
\addplot[draw=none,fill=scTabu!12] coordinates
  {(0,38.94) (30,41.26) (45,41.55) (55,41.65) (70,41.70) (85,41.73) (100,41.74)} -- cycle;
\addplot[sc line,sc dashed,draw=scFree] coordinates
  {(0,38.94) (100,41.74)};
\draw[scTabu,line width=.75pt] (axis cs:30,39.78) -- (axis cs:30,41.26);
\addplot[sc line,draw=scTabu,sc dot,mark size=1.6pt] coordinates
  {(0,38.94) (30,41.26) (45,41.55) (55,41.65) (70,41.70) (85,41.73) (100,41.74)};
\node[sc text,text=scTabu,font=\fontsize{5.8}{6.4}\selectfont\bfseries,anchor=south,yshift=2pt]
     at (axis cs:62,41.72) {Score-based};
\node[sc text,text=scFree,font=\fontsize{5.8}{6.4}\selectfont,anchor=north,yshift=-2pt]
     at (axis cs:76,40.82) {Random};
\node[sc text,text=scTabu,font=\fontsize{6.2}{7}\selectfont\bfseries,anchor=west,xshift=2.5pt,fill=white,inner sep=.6pt]
     at (axis cs:30,40.62) {+1.48};
\end{axis}
\node[sc text,font=\fontsize{6.8}{7.5}\selectfont,rotate=90] at (6pt,49pt) {Avg EM (\%)};
\node[sc text,font=\fontsize{6.8}{7.5}\selectfont] at (68pt,4pt) {Revisit rate (\%)};
\end{tikzpicture}
\vskip -3pt
\subcaption{Selective revisiting ($K{=}4$).}
\end{subfigure}\hfill
\begin{subfigure}[t]{0.495\columnwidth}
\centering
\begin{tikzpicture}
\path[use as bounding box] (0,0) rectangle (115pt,84pt);
\begin{axis}[
    sc axis,at={(20pt,18pt)},width=91pt,height=62pt,
    xmin=0,xmax=8,ymin=37.65,ymax=42.85,
    xtick={0,1,2,4,6,8},ytick={38,39,40,41,42},
    /tikz/score label/.style={sc text,text=scTabu,font=\fontsize{6.0}{6.8}\selectfont\bfseries,anchor=south,yshift=2pt,fill=white,inner sep=.3pt},
    /tikz/ref label/.style={sc text,font=\fontsize{5.6}{6.2}\selectfont,anchor=south east,yshift=1.2pt,fill=white,inner sep=.3pt},
]
\draw[scTick,sc dashed,line width=.7pt] (axis cs:0,38.05) -- (axis cs:8,38.05)
    node[ref label] {Dr.~Free 3B};
\draw[scTick,dash pattern=on .9pt off 1.5pt,line width=.75pt] (axis cs:0,39.75) -- (axis cs:8,39.75)
    node[ref label] {Dr.~Free 7B};
\addplot[sc line,line width=1.1pt,draw=scTabu,sc dot,mark size=1.7pt] coordinates
  {(0,38.94) (1,40.65) (2,41.18) (4,41.63) (6,41.86) (8,41.97)};
\node[sc text,text=scTabu,font=\fontsize{5.8}{6.4}\selectfont\bfseries,anchor=north,yshift=-4.5pt]
     at (axis cs:5.0,41.68) {\method 3B};
\node[score label,anchor=west,xshift=2.5pt,yshift=-3.5pt] at (axis cs:0,38.94) {38.9};
\node[score label,anchor=south west,xshift=1.2pt,yshift=1.5pt] at (axis cs:1,40.65) {40.7};
\node[score label,anchor=south east,xshift=1pt] at (axis cs:8,41.97) {42.0};
\end{axis}
\node[sc text,font=\fontsize{6.8}{7.5}\selectfont] at (65.5pt,4pt) {Branches ($K$)};
\end{tikzpicture}
\vskip -3pt
\subcaption{Branch scaling ($b{=}55$).}
\end{subfigure}
\vskip -2pt
\caption{\textbf{Test-time scaling on Qwen2.5-3B.} \textbf{(a)}~Score-based revisiting beats random selection. \textbf{(b)}~The first branch yields the largest gain. Panel~(a) uses one verifier and panel~(b) an ensemble of two.}
\label{fig:gating_scaling}
\vskip -0.10in
\end{figure}

Both the verifier and the search design contribute.
Weighting answers by verifier score under \cref{eq:vote} beats majority voting for every checkpoint we tested, whether candidates come from continuation, independent restarts, or scouting.
The verifier also relies on the retrieved passages, since removing or shuffling them lowers Avg on all six backbones.
On the search side, replacing the joint list with independent samples costs 0.5 points on Qwen2.5-3B, and letting branches share their context costs 0.4.

\begin{table}[t]
\centering
\newcommand{\pos}[1]{\textcolor{gaincolor}{#1}}
\newcommand{\muted}[1]{\textcolor{black!65}{#1}}
\caption{\textbf{Scouting versus restarts at matched generation length.} Differences subtract interpolated restarts from scouting at the same mean extra solver tokens. Gap is oracle minus final EM. Calls reports searches per question for scouting and restarts. Differences and means are computed before rounding, and bold Avg differences have $p<0.05$.}
\label{tab:isotok}
\vskip 0.02in
\renewcommand{\arraystretch}{1.05}
\setlength{\tabcolsep}{3.2pt}
\resizebox{\columnwidth}{!}{%
\footnotesize
\begin{tabular}{l r r r r c}
\toprule
\textbf{Backbone} & \textbf{Tokens} & \textbf{$\Delta$ Oracle} & \textbf{$\Delta$ Avg} & \textbf{$\Delta$ Gap} & \textbf{Calls} \\
\midrule
Qwen2.5-3B & \muted{418} & $\pos{+5.04}$ & $\mathbf{\pos{+0.63}}$ & $+4.41$ & \muted{6.78 / 5.47} \\
Llama-3.2-3B & \muted{559} & $\pos{+2.13}$ & $\mathbf{-0.37}$ & $+2.50$ & \muted{8.10 / 7.93} \\
Qwen3-4B & \muted{482} & $\pos{+4.20}$ & $\mathbf{\pos{+0.53}}$ & $+3.67$ & \muted{6.86 / 6.08} \\
Qwen2.5-7B & \muted{413} & $\pos{+2.91}$ & $+0.18$ & $+2.74$ & \muted{7.79 / 6.88} \\
Llama-3.1-8B & \muted{454} & $\pos{+2.64}$ & $-0.16$ & $+2.80$ & \muted{7.96 / 6.88} \\
Qwen3-8B & \muted{534} & $\pos{+3.29}$ & $+0.15$ & $+3.14$ & \muted{7.30 / 5.81} \\
\midrule
\rowcolor{rowhl}
\textbf{Mean} & 477 & $\pos{+3.37}$ & $+0.16$ & $+3.21$ & 7.46 / 6.51 \\
\bottomrule
\end{tabular}%
}
\vskip -0.06in
\end{table}

\noindent\textbf{Scouting covers more answers at the same generation length.}
To control for the extra text it generates, we compare scouting with independent restarts from the question at the same number of extra solver tokens.
Scouting reaches a correct answer more often on every backbone, by 3.4 oracle EM points on average in \cref{tab:isotok}, with about one more search per question.
Final Avg is roughly matched overall.
During training, the reference answer identifies the successful branch directly, and the extra coverage becomes supervision.

\section{Conclusion}
\label{sec:conclusion}

Self-evolving search agents have become better at choosing what to ask. We show that the failures they already produce can also teach them where to search next.
\method returns to a failed search, tries several new queries, and uses the reference answer of the synthetic question to find one that works.
The solver learns from its own recoveries with no teacher model, which can add to what RL alone achieves.
With a single greedy trajectory, \method outperforms Dr.~Free on all four shared backbones, and the gains come from multi-hop questions, where the next query matters most.
The same branches train a verifier that chooses which questions to revisit at test time, raising accuracy further on all six backbones.
A natural next step is to let the solver decide for itself when to search again, so that it can recover within a single trajectory.
The same idea may apply wherever an answer is easy to check but a good path is costly to annotate.

\section*{Impact Statement}

Learning from synthetic questions and self-generated corrections reduces the need for manual annotation of search trajectories.
It also risks reinforcing search habits that reflect omissions or biases in the underlying corpus.
An exact answer match can reward a misleading search, and the optional verifier can favor an unsupported answer when passages leave a key fact implicit.
Practical deployments should surface supporting passages, flag low confidence or source disagreement, and retain human oversight for high-stakes queries.

\begingroup
\setlength{\bibsep}{3.2pt}
\interlinepenalty=10000
\bibliography{references}
\bibliographystyle{icml2026}
\endgroup

\end{document}